\documentclass[pdflatex,sn-mathphys-num]{sn-jnl}
\usepackage{graphicx,amsmath,amssymb,amsfonts,booktabs,multirow}
\newcommand{\tablebold}[1]{\scalebox{0.95}[1]{\textbf{#1}}}
\begin{document}
\title[Evidence-Guided Local Route Cooperation]{Evidence-Guided Local Route Cooperation for Source-Free Cross-Domain Few-Shot Segmentation}
\author[1]{\fnm{Jianming} \sur{Liu}}\email{liujianming@jxnu.edu.cn}
\author[1]{\fnm{Weihuang} \sur{Nie}}\email{qfylnwh@jxnu.edu.cn}
\author*[1]{\fnm{Fan} \sur{Xu}}\email{xufan@jxnu.edu.cn}
\affil*[1]{\orgdiv{School of Artificial Intelligence}, \orgname{Jiangxi Normal University}, \orgaddress{\city{Nanchang}, \state{Jiangxi}, \country{China}}}
\abstract{In source-free cross-domain few-shot segmentation, the top-ranked representation on the support set can still make local errors on a query image. Other representations can correct them, but uniform averaging gives helpful and harmful changes equal weight. We propose Evidence-Guided Local Route Cooperation (ELRC). Each route pairs a representation with its adaptation and prediction procedure. The route with the highest support score is the anchor. The other routes are challengers. ELRC groups each challenger's changes into four actions according to whether it adds or removes foreground and whether it is more confident than the anchor. In 5-shot segmentation, ELRC uses cross-fitting to construct, select, and adapt routes on four support images, holding out each image in turn. It evaluates each action on the held-out image and applies the resulting weight to the same challenger and action type on the query image. In 1-shot segmentation, all weights default to one because no independent held-out image is available, so fusion reduces to uniform averaging. We evaluate ELRC on 8,400 episodes using DINOv3 ViT-L/16. Foreground intersection over union, averaged across classes within each domain and then across domains, reaches 71.90\% in 1-shot and 79.06\% in 5-shot. On the same episodes, ELRC outperforms our reproduction of Hierarchical Exemplar Representation Adaptation (HERA) by 3.65 and 1.83 percentage points, respectively, with gains in every domain under both settings. In 5-shot segmentation, action evaluation further improves the four-domain mean over uniform averaging of the same candidate predictions.}
\keywords{Source-free cross-domain few-shot segmentation, Vision foundation models, Cross-fitting, Prediction fusion}
\maketitle
\section{Introduction}\label{sect:1}

Cross-domain few-shot semantic segmentation aims to segment previously unseen classes in new domains using a few annotated examples from the target domain. In medical and remote sensing images, differences in appearance, scale, and background can make cues learned from support images unreliable on a query image. Vision foundation models provide transferable dense representations \cite{ref1}, but the segmentation performance of individual layers varies across tasks \cite{ref2}. With so few annotations, how can we tell which predictions to rely on when segmenting a new image?

Recent work has explored representation selection, target-domain adaptation, and prediction fusion. HERA \cite{ref3} estimates risk on the support set to select a single layer or a fused representation, then performs lightweight adaptation and calibrates its predictions. RSRM \cite{ref6} combines features from multiple layers and uses prototype matching for segmentation. These approaches illustrate how different representations can yield predictions for the same task. We call a feature representation together with its adaptation and prediction procedure a \emph{route}. We refer to the route selected by the support score as the \emph{anchor} and the other retained routes as \emph{challengers}. Selecting a single route determines which prediction to use for the entire query image, but leaves open which local corrections from other routes are worth keeping.

\begin{figure}[!htbp]\centering
\includegraphics[width=\linewidth]{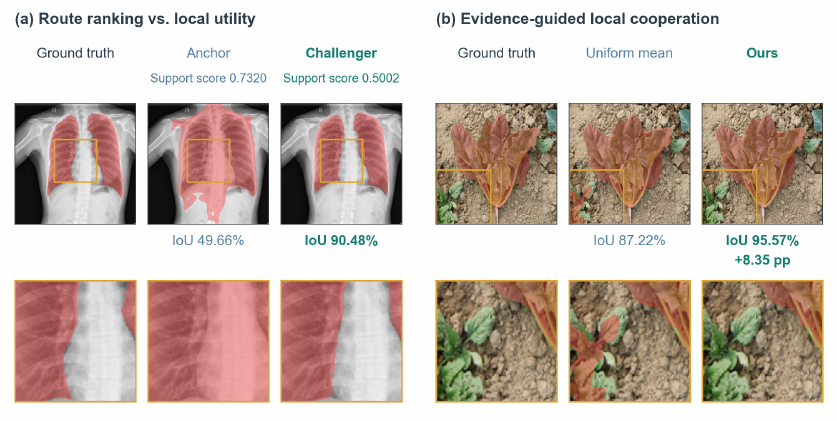}
\caption{Local complementarity and evidence-guided weighting beyond route rankings. (a) On Chest X-ray, a challenger with a lower support score corrects the anchor's false positive between the lungs. (b) On FSS-1000, uniform averaging incorrectly includes a non-target plant in the foreground. Using weights derived from action evaluation suppresses this false positive and raises foreground IoU from 87.22\% to 95.57\% on this query image. Support scores guide route selection. IoU values refer to foreground predictions on the query images shown. Red overlays indicate annotated or predicted foreground. Yellow boxes mark the regions enlarged below. Both examples are 5-shot, and predictions within each example come from the same outer fold}\label{fig:1}\end{figure}

A route's overall rank need not reflect the value of its local predictions. A lower-ranked route may recover foreground that the anchor missed or remove background pixels that the anchor incorrectly labeled as foreground. In Fig.~\ref{fig:1}(a), the challenger correctly identifies the background between the lungs where the anchor predicts foreground. Selecting the anchor alone discards such corrections, while uniform averaging gives helpful and harmful changes equal weight. In the example in Fig.~\ref{fig:1}(b), evaluating local changes on a held-out support image helps suppress a false positive on a plant outside the target object.

Given several adapted routes and a few support annotations, how can we evaluate the local changes each challenger proposes relative to the anchor and use that evidence to segment the query image? We first need to identify where each challenger changes the anchor's prediction and decide how to group those changes. We then need a way to evaluate these changes. Good performance on the images used for adaptation does not necessarily indicate that similar changes will remain effective on new images. We therefore evaluate local actions on a held-out support image and use the results for the same challenger and action type on the query image within the same fold.

Evidence-Guided Local Route Cooperation (ELRC) combines two mechanisms. \emph{Anchor-relative action decomposition} groups pixelwise disagreements into four types of local actions based on whether the challenger adds or removes foreground and whether it is more confident than the anchor. \emph{Cross-fitted action evaluation} assesses these actions on a support image excluded from route construction, selection, and adaptation in the current fold. In the 5-shot setting, this evaluation determines a weight for each challenger and action type. At each query pixel where a challenger disagrees with the anchor, ELRC uses the corresponding weight to fuse the challenger's prediction with the other predictions. In the 1-shot setting, no independent support image is available for evaluation, so all weights equal one and fusion reduces to averaging the candidate foreground probabilities.

We instantiate candidate routes by applying HERA's representation construction and adaptation procedures to DINOv3 features. Across 8,400 episodes in four domains, ELRC achieves a mean intersection over union (mIoU) of 71.90\% in the 1-shot setting and 79.06\% in the 5-shot setting. On the same episodes, ELRC outperforms our reproduction of HERA by 3.65 and 1.83 percentage points, respectively, with gains in all four domains in both settings. With identical candidate predictions, 5-shot ELRC also achieves a higher four-domain mean than both uniform averaging and fusion with permuted route--action correspondence.

Our main contributions are as follows.

\begin{enumerate}\item We introduce a framework that evaluates the local changes challengers propose relative to an anchor. It retains complementary predictions from adapted routes and uses local actions to guide probability fusion.

\item We develop a cross-fitting procedure that obtains image-level evidence from support images excluded from route construction, selection, and adaptation in the corresponding fold. Each weight applies to the same challenger and action type on the query image. In the absence of an independent observation, the weight defaults to one.

\item Across four target domains, combining multiple routes improves mean mIoU over our reproduction of HERA in both shot settings. With the same candidate predictions and outer folds, 5-shot action evaluation further improves the four-domain mean over uniform averaging. The average gains persist across the episode orders tested.\end{enumerate}

\section{Related Work}\label{sect:2}

\subsection{Matching Support and Query Images}\label{sect:2.1}
In few-shot segmentation, the support mask identifies the class to segment but leaves open how to recognize it in a new image. Early approaches used the annotated example to predict classifier parameters \cite{a24} or to construct masked proxies \cite{a21}. PANet aligns support and query prototypes through a reverse segmentation task \cite{d0}. A single prototype can obscure variation within an object. Part-aware prototypes \cite{a0} and prototype mixtures \cite{a19} capture several modes of appearance, while FPTrans learns class proxies for a linear prediction head \cite{a2}.

Other methods preserve spatial detail during matching. CANet combines dense feature comparison with iterative mask refinement \cite{d1}, and PFENet uses a query prior to guide feature enrichment \cite{a4}. Hypercorrelation squeeze \cite{d3} and volumetric cost aggregation \cite{a20} integrate correlations across feature levels. Cycle-consistent attention filters unreliable support features \cite{a1}. The background also carries information. Mining latent classes \cite{d4} strengthens feature representations of novel classes labeled as background during training. Learning non-target knowledge \cite{d9} helps separate distracting objects from the target class in the query image. These choices affect where a route makes errors. When two routes disagree, however, the disagreement alone does not identify which prediction to trust.

\subsection{Cross-Domain Transfer and Foundation Models}\label{sect:2.2}
Domain shifts can disrupt support--query matching even when the images contain the same class. PATNet maps domain-specific features into a shared space through a pyramid anchor transformation \cite{ref4}. RestNet uses residual transformations \cite{a15}, while doubly matching transformation incorporates information from the query itself \cite{a12}. A domain-rectifying adapter instead adjusts target features toward the source domain \cite{a13}. At training time, TGCM \cite{tgcm} uses one annotated target image to guide CutMix augmentation \cite{a5} of source-domain training examples. This approach requires access to the source training data.

At inference time, a few labeled support images can instead guide which features to adapt and how to adapt them. IFA \cite{ref5} iteratively mines support--query correspondences through bidirectional prediction. Informative structure adaptation identifies which parts of a trained model to update at inference time \cite{d13}. For source-free task adaptation, Liu et al. \cite{a31} add task-specific attention adapters to the feature pyramid of a pretrained backbone. They train the adapters by aligning visual embeddings across views and text embeddings with visual embeddings. ELRC uses held-out support annotations to assess local changes after the candidate routes have been adapted.

Foundation models offer several ways to use a support example. CLIP \cite{a11} provides language cues for generating segmentation priors \cite{d11}. SegGPT segments a query by conditioning on visual examples \cite{a7}. With a promptable model such as Segment Anything \cite{d17}, Matcher transfers information from a reference image through feature matching \cite{a8}, while APSeg generates prompts for cross-domain segmentation \cite{a26}.

Self-supervised vision transformers \cite{d15,a6} also provide dense features at multiple depths. Building on DINOv3 \cite{ref1}, HERA \cite{ref3} uses Hierarchical Layer Selection (HLS) to minimize Exemplar Transfer Risk (ETR) over single-layer and local-fusion candidates. Prior-Guided Regularization (PGR) refines self-attention, and Pixelwise Adaptive Calibration (PAC) adjusts the pixelwise predictions. RSRM \cite{ref6} combines Semantic-aware Feature Re-fusion, Adaptive Support Enhancement, and Hybrid Prototype Matching in a training-free framework. FSSDINO \cite{ref2} matches prototypes using frozen features. Its analysis of per-task oracle layer selection shows that intermediate layers can outperform the final-layer baseline, although the support-based and unsupervised selection rules tested did not consistently realize these gains. Even a layer that ranks below the best one on the support set can correct a local error on the query, as in Fig.~\ref{fig:1}(a). ELRC therefore retains multiple routes and evaluates the changes proposed by challengers relative to the anchor.

\subsection{Support-Guided Fusion and Held-Out Evaluation}\label{sect:2.3}
Transductive inference can use the distribution of unlabeled query features to adapt a classifier to a task \cite{d31}. Combining several predictions raises a separate question. What evidence should determine the weight of each prediction?

Support annotations can guide fusion by indicating how much to trust each prediction. FWB \cite{ref7} uses gradients of the support segmentation loss to update class features iteratively, producing multiple experts. It weights each expert's query prediction by its IoU on the support set. The cross-guidance module in SCL \cite{ref8} uses each support image in turn to segment the support set. It then uses the mean IoU for that image to weight the corresponding query prediction. FWB assigns one weight per expert and SCL one per support image. In both cases, the weight applies to the entire prediction.

Fusion weights can also be estimated from examples held out during adaptation. In few-shot classification with CLIP, HOSO \cite{ref9} holds out one support example per class to learn a global mixing coefficient for the original and adapted features. It trains the adapter on the remaining examples.

Recent methods explore how complementary predictions can refine one another. SCoRe \cite{ref20} uses leave-one-out evaluation on the support set to compare the final masks of two correction pipelines. In the region-led pipeline, the boundary expert refines the contour of the region expert's mask. In the boundary-led pipeline, the region expert corrects regions while preserving the outer contour. D$^2$-SAM3 \cite{ref21} learns class prototypes and uses correspondence reliability and prototype uncertainty to control the contribution of visual residuals. ELRC evaluates individual types of local changes proposed by adapted routes within a single backbone. On a held-out support image, it assesses how well each challenger corrects the anchor for each action type. During query fusion, the resulting weight applies only where the same challenger proposes the same type of change. This ties each local action's contribution to query fusion directly to its performance on the held-out support image.

\section{Method}\label{sect:3}

\subsection{Problem Definition and Framework Overview}\label{sect:3.1}

In source-free cross-domain few-shot segmentation, we are given a pretrained model, a support set from the target domain

\[
\mathcal{S}=\{(I_s^i,M_s^i)\}_{i=1}^{K}
\]

and a query image $I_q$. The goal is to segment the target in $I_q$ without access to source-domain data. Here, $I_s^i$ denotes the $i$th support image and $M_s^i$ its binary mask, with 1 indicating foreground and 0 indicating background. We consider $K\in\{1,5\}$. Given the images and support annotations, the model estimates the foreground probability $P_q(x)$ at each query pixel $x$ and produces a binary mask $\widehat M_q$.

A route pairs a feature representation with its adaptation and prediction procedure. We denote the set of candidate routes retained for fusion by $\mathcal R$ and refer to them simply as routes. The route $a\in\mathcal R$ selected by the support score serves as the anchor. The remaining routes are challengers.

\begin{figure}[!htbp]\centering
\makebox[\linewidth][c]{\includegraphics[width=158mm]{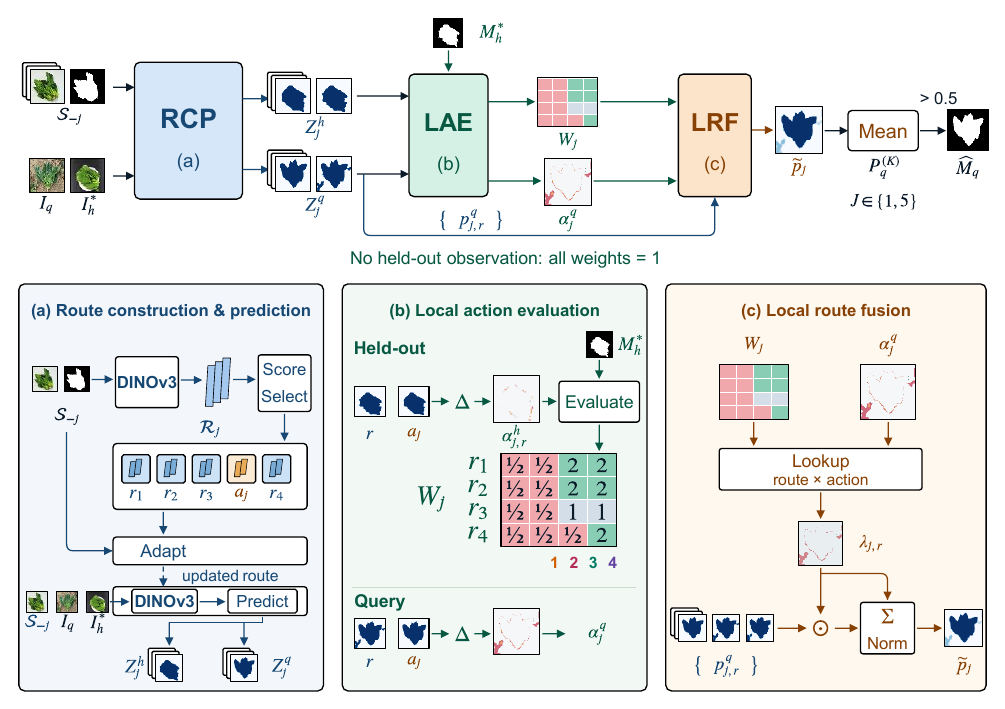}}
\caption{Evidence-Guided Local Route Cooperation. The top panel shows one 5-shot outer fold. Panels (a)--(c) detail RCP, LAE, and LRF. \emph{Adapt} uses only the four remaining support images and masks. The dashed arrow passes the adapted state to \emph{Predict}, which uses the same support set. The held-out image never serves as support for query prediction in that fold. The two DINOv3 blocks show support scoring and post-adaptation prediction with the same backbone architecture. Asterisks mark optional held-out inputs. Route adaptation and segmentation follow HERA \cite{ref3}. Blue thumbnails show foreground scores. The challengers $r_i$ and maps come from one FSS-1000 episode. $\Delta$ identifies actions 1--4 (orange, magenta, teal, purple). Gray denotes agreement. \emph{Lookup} indexes weights by challenger and action. $\odot$ denotes pixelwise multiplication. \emph{Mean} averages $J$ fused probability maps before thresholding. In 5-shot, $J=5$. In 1-shot, there is no held-out branch, all weights equal one, and $J=1$}\label{fig:2}\end{figure}

As shown in Fig.~\ref{fig:2}, ELRC uses evidence from the support set to guide local fusion in three stages. Route construction and prediction (RCP) generates the candidate predictions, local action evaluation (LAE) assesses proposed changes using support evidence, and local route fusion (LRF) combines the predictions at each query pixel.

In the 5-shot setting, we use five outer folds, holding out one support image at a time. In fold $j$, RCP uses only the other four labeled images to construct, select, and adapt the routes. With these same four images as support, each adapted route produces background and foreground score maps for both the held-out image and the query image. We denote the sets of class score maps across routes by $Z_j^h$ for the held-out image and $Z_j^q$ for the query image. In Fig.~\ref{fig:2}, $I_h=I_s^j$ and $M_h=M_s^j$ denote the held-out image and its mask in this fold.

LAE compares each challenger's predictions with the anchor's separately on the held-out and query images (Fig.~\ref{fig:2}(b)). At pixels where they disagree, LAE distinguishes four local actions based on whether the challenger adds or removes foreground and whether it is more confident than the anchor. This anchor-relative action decomposition allows different changes proposed by the same route to be evaluated separately. On the query image, LAE yields the set of action maps $\alpha_j^q$.

LAE then uses the held-out mask to assess the correctness of each type of change proposed by each challenger on the held-out image. This produces the route--action weight table $W_j$ (upper branch of Fig.~\ref{fig:2}(b)). The evaluation is cross-fitted because the held-out image is excluded from route construction, selection, and adaptation in that fold. It influences fusion through the weights and never serves as a support example for query prediction in the same fold.

Where a challenger disagrees with the anchor, LRF retrieves the weight for that challenger and action type from $W_j$. The anchor and any challengers that agree with it receive unit weight. At each query pixel, LRF computes a normalized weighted average of the routes' foreground probabilities (Fig.~\ref{fig:2}(c)). Let $J$ denote the number of fused query probability maps averaged to obtain the final probability map. In 5-shot segmentation, each outer fold contributes one map, so $J=5$.

In the 1-shot setting, the sole support example is used to construct and adapt the candidate routes. With no independent held-out observation, all action weights equal one. The same normalized fusion rule therefore reduces exactly to the arithmetic mean of the candidate foreground probabilities (Sect.~\ref{sect:3.4}). This single fused map is the final probability map ($J=1$).

\subsection{Candidate Routes and Local Action Decomposition}\label{sect:3.2}

To exploit local complementarity among candidate routes, RCP first generates a prediction for each route. LAE then compares each challenger with the anchor and groups the proposed changes into actions that can be evaluated separately.

RCP builds candidate routes on a pretrained DINOv3 ViT-L/16 backbone. For representation construction, leave-one-out support scoring, route adaptation, and the segmentation pipeline, we follow HERA \cite{ref3}. The segmentation head uses the self-support prototype (SSP) method \cite{ref18} for prototype matching. We denote the single-layer routes by $\mathcal L_s=\{12,\ldots,23\}$ and the six local-fusion configurations by $\mathcal L_f=\{24,\ldots,29\}$. RCP constructs the fused representations based on the highest-scoring single layer. To score a route, we use each support image in turn as a prediction target and the remaining support images as references. We define $Q(r)$ as the mean foreground IoU of these predictions for route $r$. In our notation, the ETR is $1-Q(r)$. To construct the ELRC candidate set, we retain the two highest-scoring routes in each group and include the fixed single-layer route 23.

\[
\mathcal R=\{23\}\cup\operatorname{Top2}_{r\in\mathcal L_s}Q(r)
\cup\operatorname{Top2}_{r\in\mathcal L_f}Q(r),
\qquad
a=\underset{r\in\mathcal R}{\arg\max}\;Q(r).
\]

Here, $\operatorname{Top2}$ returns route indices. The union contains four or five distinct routes, depending on whether route 23 is already among the top two single-layer routes. Ties favor the lower route index. The anchor $a$ is the candidate route with the highest support score. For a single-layer route, adaptation updates the parameters of the fully connected layers in the selected Transformer block's multilayer perceptron (MLP). For a local-fusion route, adaptation updates the fusion module while keeping the backbone fixed.

In the 1-shot setting, we follow HERA \cite{ref3} in using the single support image and two augmented views for scoring and adaptation. In each 5-shot outer fold, RCP uses four support images for these steps and reserves the fifth for action evaluation. Each adapted route predicts on the query image. In 5-shot, the same adapted routes also predict on the held-out image. These two sets of class score maps pass from RCP to LAE in the top panel of Fig.~\ref{fig:2}.

LAE uses the same rule to identify actions on the held-out and query images. For clarity, we omit the outer-fold and image indices below. After adaptation and segmentation refinement, each route applies softmax to obtain two class scores. Let $z_{r,0}(x)$ and $z_{r,1}(x)$ denote the background and foreground scores of route $r$ at pixel $x$, respectively. Both scores are nonnegative and their sum is positive. We define the foreground probability $p_r(x)$, binary prediction $m_r(x)$, and confidence $c_r(x)$ as follows.

\[
\begin{aligned}
p_r(x)&=\frac{z_{r,1}(x)}{z_{r,0}(x)+z_{r,1}(x)},\\
m_r(x)&=
\begin{cases}
1, & z_{r,1}(x)>z_{r,0}(x),\\
0, & z_{r,1}(x)\le z_{r,0}(x),
\end{cases}\\
c_r(x)&=\max\{z_{r,0}(x),z_{r,1}(x)\}.
\end{aligned}
\]

The values $m_r(x)=1$ and $m_r(x)=0$ denote foreground and background, respectively. Equal class scores yield a background prediction. We use $p_r$ for probability fusion and compute $c_r$ directly from the two class scores to compare how confident the challenger and the anchor are in their respective predictions.

In Fig.~\ref{fig:2}, $Z_j^v$ collects the pairs of class score maps $(z_{j,r,0}^v,z_{j,r,1}^v)$ from all candidate routes $r\in\mathcal R_j$ in fold $j$. The index $v\in\{h,q\}$ distinguishes the held-out image ($h$) from the query image ($q$). The pixelwise definitions above omit both $j$ and $v$.

For a challenger $r\ne a$, a foreground addition occurs where the anchor predicts background and the challenger predicts foreground. The reverse change is a foreground removal. Additions can recover missed foreground, while removals can eliminate false positives. Relative confidence further distinguishes changes for which the challenger is more confident from those for which the anchor is at least as confident. For example, these two types of foreground addition can be evaluated separately and receive different weights. Combining the direction of change with relative confidence gives four action types, denoted by $\alpha_r(x)$.

\begin{center}
\centering
\setlength{\tabcolsep}{0pt}\renewcommand{\arraystretch}{1.25}\small
\begin{tabular*}{\linewidth}{@{\extracolsep{\fill}}cll@{}}\toprule
\tablebold{$\alpha_r(x)$} & \tablebold{Action type} & \tablebold{Conditions}\\
\midrule
1 & \shortstack[l]{Foreground addition,\\challenger more confident} & $m_a(x)=0,\ m_r(x)=1,\ c_r(x)>c_a(x)$\\\addlinespace[4pt]
2 & \shortstack[l]{Foreground addition,\\anchor at least as confident} & $m_a(x)=0,\ m_r(x)=1,\ c_r(x)\le c_a(x)$\\\addlinespace[4pt]
3 & \shortstack[l]{Foreground removal,\\challenger more confident} & $m_a(x)=1,\ m_r(x)=0,\ c_r(x)>c_a(x)$\\\addlinespace[4pt]
4 & \shortstack[l]{Foreground removal,\\anchor at least as confident} & $m_a(x)=1,\ m_r(x)=0,\ c_r(x)\le c_a(x)$\\
\bottomrule\end{tabular*}
\end{center}

The comparison operator $\Delta$ in Fig.~\ref{fig:2}(b) applies these rules separately to the held-out and query predictions to generate their action maps. When the two routes predict the same class, we set $\alpha_r(x)=0$ to indicate no class change. Each pixel where the routes disagree belongs to exactly one action type. The region for action type $t$ is $\Omega_{r,t}=\{x:\alpha_r(x)=t\}$, with $t\in\{1,2,3,4\}$. Comparing the two predictions determines the action type. As described in Sect.~\ref{sect:3.3}, LAE then uses the held-out mask to evaluate each type of change and derive its fusion weight. This allows different actions proposed by the same route to be evaluated and weighted separately. Where the routes agree, the challenger's probability still enters the fusion with unit weight.

\subsection{Cross-Fitted Action Evaluation}\label{sect:3.3}

LAE uses cross-fitting to evaluate local actions on held-out support images and convert the results into fusion weights (upper branch of Fig.~\ref{fig:2}(b)). In the 5-shot setting, we hold out each support image in turn for evaluation and use the remaining four to construct and adapt the routes. For each outer fold $j\in\{1,\ldots,5\}$, we partition the support set as follows.

\[
\mathcal H_j=\{(I_s^j,M_s^j)\},
\qquad
\mathcal S_{-j}=\mathcal S\setminus\mathcal H_j.
\]

RCP uses only the four images in $\mathcal S_{-j}$ to score routes, construct fused representations, select routes, and adapt them as described in Sect.~\ref{sect:3.2}. This yields the candidate set $\mathcal R_j$ and the anchor $a_j$ for fold $j$. The inner leave-one-out predictions required for scoring and adaptation also use only these four images. After adaptation, the routes use $\mathcal S_{-j}$ as support to predict masks for both the held-out image $I_s^j$ and the query image $I_q$. The held-out mask $M_s^j$ is used exclusively for the action evaluation described below.

On the held-out image, LAE compares the prediction of each challenger $r\in\mathcal R_j\setminus\{a_j\}$ with that of the anchor in the same fold to identify action types according to Sect.~\ref{sect:3.2}. The superscript $h$ denotes quantities on the held-out image. Let $m^h_{j,r}(x)$ and $\alpha^h_{j,r}(x)$ denote the challenger's binary prediction and action type at pixel $x$, respectively. The set of pixels where the challenger proposes action type $t$ is

\[
\Omega^h_{j,r,t}=\{x:\alpha^h_{j,r}(x)=t\},
\qquad t\in\{1,2,3,4\}.
\]

LAE compares the challenger's predictions in this region with the held-out mask and counts the pixels where the proposed changes are correct or incorrect (the \emph{Evaluate} step in Fig.~\ref{fig:2}(b)). For a nonempty region, we define the action utility as follows.

\[
\begin{aligned}
N^+_{j,r,t}
&=\left|\{x\in\Omega^h_{j,r,t}:m^h_{j,r}(x)=M_s^j(x)\}\right|,\\
N^-_{j,r,t}
&=|\Omega^h_{j,r,t}|-N^+_{j,r,t},\\
u_{j,r,t}
&=\frac{N^+_{j,r,t}-N^-_{j,r,t}}{N^+_{j,r,t}+N^-_{j,r,t}},
\qquad |\Omega^h_{j,r,t}|>0.
\end{aligned}
\]

Here, $|\cdot|$ denotes the number of pixels. After preprocessing, the masks in all four domains contain binary foreground and background labels, which we use for evaluation. At each pixel of disagreement, the challenger and the anchor predict opposite classes. A correct prediction by the challenger therefore corrects an error by the anchor. For a nonempty region, $u_{j,r,t}>0$ means that correct changes outnumber incorrect ones, and we record one success. If $u_{j,r,t}\le 0$, we record one failure, including when the two counts are equal. An empty region yields no observation. The success and failure counts $s_{j,r,t}$ and $f_{j,r,t}$ are thus given by

\[
(s_{j,r,t},f_{j,r,t})=
\begin{cases}
(1,0), & |\Omega^h_{j,r,t}|>0\ \text{and}\ u_{j,r,t}>0,\\
(0,1), & |\Omega^h_{j,r,t}|>0\ \text{and}\ u_{j,r,t}\le 0,\\
(0,0), & |\Omega^h_{j,r,t}|=0.
\end{cases}
\]

Each combination of held-out image, challenger, and action type contributes at most one image-level observation. Pixel counts determine the utility but do not affect the number of observations. We use a fixed, symmetric mapping to convert the evaluation result into a relative fusion weight.

\[
w_{j,r,t}=2^{\,s_{j,r,t}-f_{j,r,t}}.
\]

A success, a failure, and no observation yield multipliers of $2$, $1/2$, and $1$, respectively. With $1$ as the neutral multiplier, positive and negative evaluations produce adjustments of equal magnitude in opposite directions on a logarithmic scale. We arrange the four weights for each challenger in a table $W_j$, with one row per challenger and one column per action type, so that $W_j[r,t]=w_{j,r,t}$ (right side of Fig.~\ref{fig:2}(b)). Each fold constructs and uses its own weight table.

Within each fold, the same adapted routes generate the held-out and query predictions. LAE compares the query predictions according to Sect.~\ref{sect:3.2} to produce the action maps $\alpha_j^q$ (lower branch of Fig.~\ref{fig:2}(b)) and passes them to LRF along with $W_j$. LRF applies each weight only to the same challenger and action type on the query image within that fold (Sect.~\ref{sect:3.4}). The predictions on each image independently determine where the actions occur. Only the challenger and action type need to match across the two images.

\subsection{Local Route Fusion and Unified Prediction}\label{sect:3.4}

LRF uses the weight table $W_j$ and query action maps $\alpha_j^q$ from LAE to fuse the query foreground probabilities produced by RCP (Fig.~\ref{fig:2}(c)). Let $p^q_{j,r}(x)$ denote the foreground probability predicted by route $r$ at query pixel $x$ in fold $j$. When challenger $r$ disagrees with the anchor, LRF uses the action type $\alpha^q_{j,r}(x)$ at that pixel to look up the weight for the same challenger and action type in the same fold. The fusion weight for route $r$ at query pixel $x$ is

\[
\lambda_{j,r}(x)=
\begin{cases}
1, & r=a_j,\\
1, & r\ne a_j,\ \alpha^q_{j,r}(x)=0,\\
w_{j,r,\alpha^q_{j,r}(x)},
& r\ne a_j,\ \alpha^q_{j,r}(x)\in\{1,2,3,4\}.
\end{cases}
\]

The anchor always receives unit weight. A challenger also receives unit weight wherever it predicts the same class as the anchor. At each pixel where the two disagree, LRF uses exactly one entry for that challenger, $W_j[r,\alpha^q_{j,r}(x)]$. This lookup yields a spatial weight map for each route (center of Fig.~\ref{fig:2}(c)). LRF computes the fused prediction for fold $j$ as a normalized weighted average of the foreground probabilities across all routes.

\[
\widetilde p_j(x)=
\frac{\displaystyle\sum_{r\in\mathcal R_j}\lambda_{j,r}(x)\,p^q_{j,r}(x)}
{\displaystyle\sum_{r\in\mathcal R_j}\lambda_{j,r}(x)}.
\]

In Fig.~\ref{fig:2}(c), $\odot$ denotes elementwise multiplication and $\Sigma$ denotes summation over routes. \emph{Norm} divides the weighted sum by the sum of the weights at that pixel. Each route contributes its own foreground probability. Because the weight depends on the local action type, the same route can contribute differently in regions where it proposes different changes.

In the 5-shot setting, the \emph{Mean} operation at the end of the top panel in Fig.~\ref{fig:2} averages the five fused probability maps with equal weights to obtain the final foreground probability.

\[
P_q^{(5)}(x)=\frac{1}{5}\sum_{j=1}^{5}\widetilde p_j(x).
\]

The candidate routes and anchor may vary across folds. Each fold derives and uses its own action evidence. Averaging the complete probability maps requires no matching or merging of routes across folds.

In the 1-shot setting, there is no independent held-out observation. Each action therefore has $s=f=0$, which gives $w=1$. All spatial weights are consequently equal to one, so the normalized weighted average reduces exactly to the arithmetic mean of the candidate routes' foreground probabilities.

\[
P_q^{(1)}(x)=
\frac{1}{|\mathcal R^{(1)}|}
\sum_{r\in\mathcal R^{(1)}}p_r^q(x).
\]

Here, $\mathcal R^{(1)}$ denotes the set of routes constructed from the single support image and its augmented views, and $p_r^q$ denotes the query foreground probability predicted by route $r$. Both settings use the same fusion rule. The 1-shot setting retains a single fused output ($J=1$), whereas the 5-shot setting averages the outputs of five folds ($J=5$), as shown in the top panel of Fig.~\ref{fig:2}. Finally, we threshold the foreground probability for the corresponding shot setting to obtain the binary mask.

\[
\widehat M_q(x)=
\begin{cases}
1, & P_q^{(K)}(x)>\frac12,\\
0, & P_q^{(K)}(x)\le\frac12,
\end{cases}
\qquad K\in\{1,5\}.
\]

A probability of exactly $1/2$ yields a background prediction. Fusion uses only the route predictions and the action evaluations obtained from the support set.

\section{Experiments}\label{sect:4}

\subsection{Experimental Setup}\label{sect:4.1}

Following HERA \cite{ref3}, we evaluate 1-shot and 5-shot segmentation on ISIC \cite{ref13,ref14}, Chest X-ray \cite{ref15}, DeepGlobe \cite{ref16}, and FSS-1000 \cite{ref17}. Each episode consists of a set of annotated support images and one query image to segment. For each shot setting, ISIC, Chest X-ray, and DeepGlobe contribute 600 episodes each. On FSS-1000, each of the 2,400 images across 240 test classes serves once as the query in each setting. This gives 4,200 episodes per setting and 8,400 in total. Within each setting, we use identical support sets, query images, and episode order for all methods in our paired experiments, including reproduced baselines and internal controls. The two settings share the same query images. For each query, the 1-shot support image comes from the corresponding 5-shot support set.

Our primary metric is foreground mean intersection over union (mIoU), macro-averaged across classes. For each class within a target domain, we sum the foreground intersection counts and union counts separately over all query images of that class. We divide the total intersection by the total union to obtain the class IoU, then average the class IoUs to obtain the domain mIoU. The overall score is the unweighted mean of the four domain scores. For paired comparisons, we also compute the difference in foreground IoU between two methods on each episode and report the mean of these differences.

We use a pretrained DINOv3 ViT-L/16 \cite{ref1} backbone and resize all input images to $400\times400$ pixels. For adaptation, we minimize cross-entropy loss using Adam \cite{ref19} with a learning rate of $1.3\times10^{-3}$. We follow the official HERA implementation \cite{ref3} for the underlying adaptation and parameter updates. Candidate route construction, outer-fold partitioning, and probability fusion follow Sect.~\ref{sect:3}. We run the main experiments on a single NVIDIA RTX 4090 GPU with the random seed for model initialization fixed at 0.

\subsection{Main Results and Controlled Comparisons}\label{sect:4.2}

Table~\ref{table:1} compares ELRC with representative cross-domain few-shot segmentation methods in the 1-shot and 5-shot settings across four target domains. We compute all reported mIoU gains from unrounded scores and round the differences to two decimal places. Gains calculated directly from the displayed scores may therefore differ by 0.01 percentage points.

\begin{tableorg}[!htbp]
\centering
\makebox[\linewidth][c]{\begin{minipage}{158mm}\centering
\caption{Cross-domain few-shot segmentation performance on four target domains}\label{table:1}
\setlength{\tabcolsep}{0pt}\renewcommand{\arraystretch}{1.25}\small
\begin{tabular*}{\linewidth}{@{\extracolsep{\fill}}lllccccc@{}}\toprule
\tablebold{Method} & \tablebold{Source} & \tablebold{Backbone} & \tablebold{ISIC} & \tablebold{Chest X-ray} & \tablebold{DeepGlobe} & \tablebold{FSS-1000} & \tablebold{Mean}\\
\midrule
\multicolumn{8}{@{}l}{\tablebold{Literature results with source-domain segmentation training}}\\
PATNet$^{\dagger}$ \cite{ref4} & ECCV'22 & ResNet-50 & 41.2/53.6 & 66.6/70.2 & 37.9/43.0 & 78.6/81.2 & 56.1/62.0\\
IFA$^{\dagger}$ \cite{ref5} & CVPR'24 & ResNet-50 & 66.3/69.8 & 74.0/74.6 & 50.6/58.8 & 80.1/82.4 & 67.8/71.4\\
LoEC$^{\dagger}$ \cite{ref12} & CVPR'25 & ViT-B & 52.9/62.4 & 83.9/84.1 & 42.1/51.5 & 81.1/83.7 & 65.0/70.4\\
\midrule
\multicolumn{8}{@{}l}{\tablebold{Literature results without source-domain segmentation training}}\\
ABCDFSS$^{\dagger}$ \cite{ref11} & CVPR'24 & ResNet-50 & 45.7/53.3 & 79.8/81.4 & 42.6/49.0 & 74.6/76.2 & 60.7/65.0\\
FSSDINO$^{\dagger}$ \cite{ref2} & arXiv'26 & DINOv3~ViT-B & 55.96/61.67 & --- & 49.41/59.78 & --- & ---\\
HERA$^{\dagger}$ \cite{ref3} & CVPR'26 & DINOv3~ViT-L/16 & 61.2/\tablebold{73.6} & 85.8/87.9 & 44.6/63.4 & 81.6/86.7 & 68.3/77.9\\
MPA$^{\dagger}$ \cite{ref10} & CVPR'26 & ResNet-50 & \tablebold{71.1}/71.3 & \tablebold{89.0}/\tablebold{90.6} & \tablebold{53.1}/59.4 & 80.2/80.8 & \tablebold{73.4}/75.5\\
RSRM$^{\dagger}$ \cite{ref6} & ECCV'26 & DINOv3~ViT-B/16 & 55.73/62.55 & 85.44/87.01 & 49.71/58.88 & 82.67/83.89 & 68.39/73.08\\
\midrule
\multicolumn{8}{@{}l}{\tablebold{Our paired experiments without source-domain segmentation training}}\\
HERA (rep.) & CVPR'26 & DINOv3~ViT-L/16 & 62.05/71.32 & 85.20/87.44 & 43.81/63.33 & 81.95/86.80 & 68.25/77.22\\
Fixed-L23 & Control & DINOv3~ViT-L/16 & 57.00/65.87 & 82.39/86.90 & 49.44/63.70 & 81.50/83.77 & 67.58/75.06\\
\tablebold{ELRC (ours)} & This work & DINOv3~ViT-L/16 & 63.69/72.55 & 87.79/88.75 & 50.47/\tablebold{65.72} & \tablebold{85.67}/\tablebold{89.21} & 71.90/\tablebold{79.06}\\
\bottomrule\end{tabular*}
\par\smallskip\begin{minipage}{\linewidth}\footnotesize \emph{Note.} Each pair of scores gives 1-shot / 5-shot mIoU (\%). The mean assigns equal weight to each domain. The dagger ($^{\dagger}$) marks results reported in the original studies under their respective settings. The last group reports our paired experiments, including our reproduction of HERA (rep.). We group methods by whether they use additional source-domain segmentation training, excluding general backbone pretraining. For MPA, we report the original \emph{w/o Source-Training} configuration. A dash (---) indicates an unreported result. Bold scores indicate the highest mIoU for each domain and the highest four-domain mean, separately for 1-shot and 5-shot. We retain the original precision of published values and report our results to two decimal places.\end{minipage}
\end{minipage}}
\end{tableorg}

ELRC achieves a four-domain mean mIoU of 71.90\% in 1-shot and 79.06\% in 5-shot. The latter is the highest 5-shot mean in Table~\ref{table:1}. Compared with our reproduction of HERA on the same backbone and episodes, ELRC gains 3.65 and 1.83 percentage points, respectively, with improvements in all four domains under both settings. The 1-shot gain over HERA reaches 6.66 percentage points on DeepGlobe. On FSS-1000, ELRC achieves 85.67\% in 1-shot and 89.21\% in 5-shot. Relative to Fixed-L23, the four-domain mean increases by 4.32 and 4.00 percentage points, respectively. These results show the benefit of combining multiple routes over selecting a single route for the entire image. In 1-shot, ELRC averages the candidate probabilities with equal weights. In 5-shot, it also uses evidence from held-out support images to determine local fusion weights.

Table~\ref{table:2} examines the contributions of multi-route fusion and action evaluation. All strategies use the same outer folds and candidate predictions. We define Fold-HLS as a control that applies HLS within each outer fold and averages the resulting anchor predictions. Uniform averaging gives all candidate predictions within each fold equal weight. ELRC sets local weights by evaluating actions on the held-out image. The permutation control retains the candidate predictions and weight values but shuffles the assignment of weights to challenger--action pairs. Comparing ELRC with uniform averaging measures the gain from action weighting. Comparing it with the permutation control tests the value of applying each weight to the corresponding challenger and action type.

\begin{tableorg}[!htbp]
\centering
\caption{Comparison of 5-shot fusion strategies using the same candidate predictions}\label{table:2}
\setlength{\tabcolsep}{0pt}\renewcommand{\arraystretch}{1.25}\small
\begin{tabular*}{\linewidth}{@{\extracolsep{\fill}}lccccc@{}}\toprule
\tablebold{Method} & \tablebold{ISIC} & \tablebold{Chest X-ray} & \tablebold{DeepGlobe} & \tablebold{FSS-1000} & \tablebold{Mean}\\
\midrule
Fold-HLS & 72.45 & 86.92 & 65.20 & 87.10 & 77.92\\
Uniform averaging & 71.62 & 88.57 & \tablebold{65.90} & 88.76 & 78.71\\
\shortstack[l]{Permuted route--action\\correspondence} & 72.34 & 88.60 & 65.81 & 89.00 & 78.94\\
\tablebold{ELRC (ours)} & \tablebold{72.55} & \tablebold{88.75} & 65.72 & \tablebold{89.21} & \tablebold{79.06}\\
\bottomrule\end{tabular*}
\par\smallskip\begin{minipage}{\linewidth}\footnotesize \emph{Note.} Scores are class-macro foreground mIoU (\%) over all 4,200 5-shot episodes. All strategies share the same candidate predictions and outer folds. The mean assigns equal weight to each of the four domains. Bold scores indicate the highest value in each column.\end{minipage}
\end{tableorg}

ELRC achieves the highest mIoU in Table~\ref{table:2} on ISIC, Chest X-ray, and FSS-1000. On DeepGlobe, uniform averaging achieves 65.90\% mIoU and ELRC achieves 65.72\%. ELRC's four-domain mean mIoU exceeds that of Fold-HLS by 1.14 percentage points. With the same candidate predictions and outer folds, action evaluation improves the four-domain mean over uniform averaging by 0.34 percentage points. The gain of 0.12 percentage points over the permutation control supports the value of matching weights to the correct challenger--action pairs in this setting. At the episode level, the mean paired differences in foreground IoU favor ELRC by 0.52 percentage points over uniform averaging and 0.29 percentage points over the permutation control.

\subsection{Ablation Studies and Analysis}\label{sect:4.3}

Table~\ref{table:3} shows how performance changes as we successively add outer-fold prediction, fusion across routes, and action evaluation to the HERA baseline. Fold-HLS retains the anchor in each fold and averages the anchor predictions across folds. Uniform averaging also includes the predictions of the challengers retained by RCP. With the same candidate predictions, full ELRC uses LAE to estimate action weights and LRF to apply them according to the challenger and action type at each query pixel. We compare all configurations on the same query images.

\begin{tableorg}[!htbp]
\centering
\caption{Stepwise ablation of ELRC in the 5-shot setting}\label{table:3}
\setlength{\tabcolsep}{0pt}\renewcommand{\arraystretch}{1.25}\small
\begin{tabular*}{\linewidth}{@{\extracolsep{\fill}}lcccr@{}}\toprule
\tablebold{Configuration} & \tablebold{\shortstack[c]{Outer-fold\\prediction\\and averaging}} & \tablebold{\shortstack[c]{Multi-route\\fusion}} & \tablebold{\shortstack[c]{Weighting based\\on action\\evaluation}} & \tablebold{\shortstack[r]{Mean\\mIoU}}\\
\midrule
HERA baseline & --- & --- & --- & 77.22\\
Fold-HLS & $\checkmark$ & --- & --- & 77.92\\
Uniform averaging & $\checkmark$ & $\checkmark$ & --- & 78.71\\
\tablebold{Full ELRC} & $\checkmark$ & $\checkmark$ & $\checkmark$ & \tablebold{79.06}\\
\bottomrule\end{tabular*}
\par\smallskip\begin{minipage}{\linewidth}\footnotesize \emph{Note.} Using all 4,200 5-shot episodes, we compute class-macro foreground mIoU (\%) separately for each domain and average the four scores with equal weights. The HERA baseline is our reproduction of HERA \cite{ref3}. A check mark ($\checkmark$) indicates that a component is enabled and a dash (---) that it is omitted. The highest score is in bold.\end{minipage}
\end{tableorg}

The four-domain mean mIoU increases at each step from Fold-HLS to uniform averaging across routes and then to weighting based on action evaluation. Full ELRC achieves the highest score among the configurations in Table~\ref{table:3}. These gains reflect the combined benefits of retaining complementary predictions and using support evidence to adjust their local contributions.

We compare four ways of grouping disagreement pixels for evaluation on two batches of 400 5-shot episodes each (Table~\ref{table:4}). All variants share the same candidate predictions and outer folds within each batch. Route-level disagreement weighting groups all disagreement pixels for each challenger together. The two binary groupings distinguish either the direction of the change (foreground addition or removal) or the relative confidence of the two routes (whether the challenger is more confident than the anchor). ELRC combines both criteria to evaluate four action types separately.

For each grouping, we count correct and incorrect changes within each group on the held-out image and apply the same rule to convert the result into a weight. On the query image, this weight applies only to disagreement pixels in the corresponding group for the same challenger. The anchor and any challengers that agree with it receive unit weight.

\begin{tableorg}[!htbp]
\centering
\caption{Segmentation performance at different levels of evaluation granularity in two 5-shot batches}\label{table:4}
\setlength{\tabcolsep}{0pt}\renewcommand{\arraystretch}{1.25}\small
\begin{tabular*}{\linewidth}{@{\extracolsep{\fill}}lrrrr@{}}\toprule
 & \multicolumn{2}{c}{\tablebold{Initial batch}} & \multicolumn{2}{c@{}}{\tablebold{Confirmation batch}}\\
\cmidrule(lr){2-3}\cmidrule(l){4-5}
\tablebold{Method} & \tablebold{mIoU (\%)} & \tablebold{$\Delta$ (pp)} & \tablebold{mIoU (\%)} & \tablebold{$\Delta$ (pp)}\\
\midrule
Uniform averaging & 76.71 & $-$0.30 & 77.80 & $-$0.19\\
\shortstack[l]{Permuted route--action\\correspondence (four actions)} & 76.70 & $-$0.31 & 77.87 & $-$0.12\\
Route-level disagreement weighting & 77.16 & +0.15 & 78.14 & +0.15\\
Direction only & 77.02 & +0.01 & 77.95 & $-$0.05\\
Relative confidence only & 77.17 & +0.16 & 78.17 & +0.18\\
\tablebold{Four actions (ELRC)} & 77.01 & --- & 77.99 & ---\\
\bottomrule\end{tabular*}
\par\smallskip\begin{minipage}{\linewidth}\footnotesize \emph{Note.} Each batch contains 100 episodes from each of the four target domains. We compute class-macro foreground mIoU over the classes represented in each domain and average the four domain scores with equal weights. For each row, $\Delta$ is the four-domain mean mIoU of that method minus that of four-action ELRC in the same batch. Differences are calculated from unrounded scores and expressed in percentage points (pp).\end{minipage}
\end{tableorg}

All four groupings improve the four-domain mean over uniform averaging in both batches. ELRC gains 0.30 percentage points over uniform averaging in the initial batch and 0.19 in the confirmation batch. It also outperforms the permutation control in both batches. Route-level disagreement weighting exceeds ELRC by 0.15 percentage points in each batch, while grouping by relative confidence alone exceeds ELRC by 0.16 and 0.18 percentage points, respectively. In these two batches, held-out evaluation improves fusion even when all disagreement pixels for a given challenger share one weight.

The average gains persist across the three episode orders tested (original, reversed, and reordered by a fixed hash). Across these orders, ELRC improves the four-domain mean over HERA by 3.47--3.84 percentage points in 1-shot. In 5-shot, the gains over uniform averaging and the permutation control are 0.22--0.31 and 0.25--0.35 percentage points, respectively. We use a fixed set of 100 episodes per domain for each shot setting. The two alternative orders account for 1,600 additional episode evaluations.

\begin{figure}[!htbp]\centering
\includegraphics[width=\linewidth]{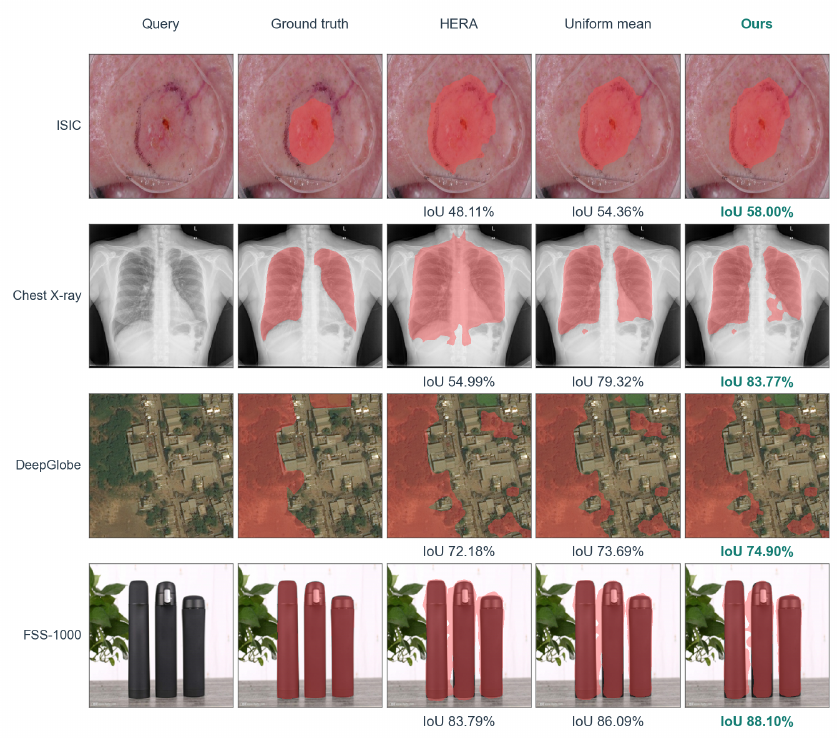}
\caption{Examples of 5-shot segmentation in the four target domains. From top to bottom, the rows show ISIC, Chest X-ray, DeepGlobe, and FSS-1000. From left to right, the columns show the query image, ground truth, HERA, uniform averaging across routes, and ELRC. Red overlays indicate annotated or predicted foreground. The number below each prediction gives the foreground IoU (\%) of the displayed mask}\label{fig:3}\end{figure}

Fig.~\ref{fig:3} illustrates how local route cooperation improves segmentation in four examples. ELRC reduces oversegmentation around the lesion in ISIC, suppresses false positives between the lungs in Chest X-ray, reduces false positives outside the target region in DeepGlobe, and follows the object contours more closely in FSS-1000. In these examples, evaluating actions on the support set improves foreground IoU over uniform averaging by 3.64, 4.45, 1.21, and 2.01 percentage points, respectively.

\subsection{Computational Complexity, Processing Time, and Peak GPU Memory Usage}\label{sect:4.4}

In a separate timing study, ELRC and uniform averaging took similar amounts of time per episode with the same candidate routes and outer folds. Adapting multiple routes accounts for most of the computation. The 5-shot setting also requires candidate construction and prediction in each of the five outer folds. We examine the computational cost of these steps, processing time, and peak GPU memory usage.

The main computational steps are route scoring, candidate adaptation, and prediction. Let $|\mathcal R_j|$ denote the number of routes retained in fold $j$ and $N$ the number of pixels in the query image. Once the candidate predictions are available, action identification, weighting, and normalized fusion operate on each pixel of each route and take $O(|\mathcal R_j|N)$ time per fold. The weight table stores four multipliers per challenger. In the 5-shot setting, ELRC reconstructs and adapts four or five candidate routes in each of the five outer folds. This amounts to 20--25 candidate adaptations across the outer folds, with predictions generated for both the held-out and query images in each fold. In the 1-shot setting, ELRC constructs the candidate set and generates predictions once. The full implementation also performs the underlying scoring and parameter updates inherited from HERA. We measure processing time separately to capture the cost of the full implementation.

We benchmarked HERA, Fixed-L23, uniform averaging across routes, and ELRC on the same RTX 4090 GPU using identical input resolution and paired episodes. The four domains, two shot settings, and four methods yielded 32 measurement conditions. For each condition, we ran one warm-up episode and measured the next three. For each method and shot setting, we report the mean processing time across all measured episodes in the four domains and the maximum GPU memory usage observed during those measurements. We synchronized CUDA immediately before and after each timed interval. Timing covered adaptation and prediction per episode, including scoring, evidence collection, fusion, and parameter updates. It excluded model loading, data loading, and transfers from the CPU to the GPU. We used PyTorch to record peak allocated CUDA memory. Table~\ref{table:5} summarizes the measurements.

\begin{tableorg}[!htbp]
\centering
\caption{Processing time per episode and peak GPU memory usage}\label{table:5}
\setlength{\tabcolsep}{0pt}\renewcommand{\arraystretch}{1.25}\small
\begin{tabular*}{\linewidth}{@{\extracolsep{\fill}}clrrr@{}}\toprule
\tablebold{Shot} & \tablebold{Method} & \tablebold{\shortstack[r]{Time\\(s/episode)}} & \tablebold{\shortstack[r]{Time relative\\to HERA}} & \tablebold{\shortstack[r]{Peak GPU\\memory (GiB)}}\\
\midrule
1 & HERA & 1.208 & 1.00$\times$ & 2.86\\
1 & Fixed-L23 & 0.206 & 0.17$\times$ & 2.81\\
1 & Uniform averaging & 2.592 & 2.15$\times$ & 2.89\\
1 & \tablebold{ELRC (ours)} & 2.579 & 2.14$\times$ & 2.89\\
\midrule
5 & HERA & 2.372 & 1.00$\times$ & 3.32\\
5 & Fixed-L23 & 0.695 & 0.29$\times$ & 3.30\\
5 & Uniform averaging & 22.643 & 9.55$\times$ & 3.31\\
5 & \tablebold{ELRC (ours)} & 22.629 & 9.54$\times$ & 3.31\\
\bottomrule\end{tabular*}
\par\smallskip\begin{minipage}{\linewidth}\footnotesize \emph{Note.} All measurements used the same RTX 4090 GPU. Time includes adaptation to the target task and prediction, averaged over the measured episodes across all four domains for each method and shot setting. Time ratios use our reproduction of HERA \cite{ref3} as the reference (1.00$\times$) within each shot setting. Peak GPU memory is the maximum allocated CUDA memory recorded by PyTorch across the corresponding measurements.\end{minipage}
\end{tableorg}

ELRC took 2.579 seconds per episode in 1-shot and 22.629 seconds in 5-shot, corresponding to 2.14 and 9.54 times the processing time of HERA, respectively. Peak GPU memory usage was 2.89 GiB in 1-shot and 3.31 GiB in 5-shot, close to the corresponding HERA values of 2.86 and 3.32 GiB. These memory measurements are consistent with the sequential execution of candidate routes.

Each outer fold provides at most one observation per challenger and action type. The five folds require 20--25 candidate adaptations per episode, which may limit the use of ELRC when latency is critical.

\section{Conclusion}\label{sect:5}

We introduced Evidence-Guided Local Route Cooperation (ELRC) for source-free cross-domain few-shot segmentation. ELRC retains multiple routes and evaluates the local changes that each challenger proposes relative to the anchor. It groups these changes into four action types based on their direction and the relative confidence of the two routes. In the 5-shot setting, ELRC uses cross-fitting with one held-out support image per outer fold. Within each fold, ELRC evaluates local actions on that image and applies each resulting weight to the same challenger and action type on the query image. A single fusion rule yields uniform averaging in 1-shot and evidence-guided weighting in 5-shot.

Across 8,400 episodes in four target domains, ELRC improved the four-domain mean mIoU over our reproduction of HERA by 3.65 percentage points in 1-shot and 1.83 percentage points in 5-shot. In 5-shot, ELRC also achieved a higher four-domain mean mIoU than both uniform averaging and fusion with permuted route--action correspondence. In both 400-episode batches, assigning one weight to all disagreement pixels of each challenger also improved on uniform averaging and yielded a higher mean mIoU than the four-action scheme. These results suggest that held-out evidence can guide local fusion even with coarser action groups. How best to choose the grouping when support evidence is scarce remains open.

\backmatter
\section*{Acknowledgment}
This work was supported in part by the National Natural Science Foundation of China under Grant (62266022,62562037), and in part by the Natural Science Foundation of Jiangxi Province, China, under Grant (20242BAB25110,20224ACB202010). 
\section*{Use of AI-assisted tools}
The authors used AI tools to assist with translation from Chinese, drafting, and language revision of the manuscript.
\setlength{\bibsep}{0.8em}

\end{document}